\documentclass[10pt,twocolumn,letterpaper]{article}

\usepackage[pagenumbers]{cvpr} % To force page numbers, e.g. for an arXiv version
\usepackage{multirow}
\usepackage[table]{xcolor}
\usepackage{tabularx}
\usepackage{ragged2e}
\usepackage{amssymb}
\usepackage{algorithm}
\usepackage{algpseudocode}
\definecolor{cvprblue}{rgb}{0.21,0.49,0.74}
\usepackage[pagebackref,breaklinks,colorlinks,allcolors=cvprblue]{hyperref}

\def\confName{CVPR}
\def\confYear{2027}

\title{Leave Traces Wherever It Goes: Localized Watermark Recovery for Image-to-Video Generation}

\author{
Yu-Feng Chen$^{1}$ \quad
Wei-Han Chen$^{2}$ \quad
Chun-Shien Lu$^{1}$ \quad
Jun-Cheng Chen$^{1}$ \\[0.5em]
$^{1}$ Academia Sinica \quad
$^{2}$ University of British Columbia
}

\begin{document}
\maketitle
\begin{abstract}
Although existing image watermarking methods are robust to standard distortions, image-to-video (I2V) generation introduces object motion, viewpoint changes, and scene transitions that can progressively weaken watermark evidence across frames. This allows an adversary to exploit this degradation by discarding early frames with stronger watermark evidence and sharing only a later clip. Moreover, usable watermark signals may persist only in parts of the retained frames when the scene changes. These challenges motivate a training framework that models I2V-induced transformations for localized watermark recovery.
We propose \textbf{Temporal Resiliency and Adaptive Instance Localization (TRAIL)}, a localized watermarking framework trained with an \textbf{I2V-simulated noise layer} for I2V provenance tracing. The layer uses instruction-based image editing with source-preserving prompts to synthesize camera-view variations guided by an empirical I2V transformation prior and to replace backgrounds. We pair the edited images with masks reconstructed using image correspondences to provide adaptive supervision for localized watermark recovery without sampling full I2V sequences during training.
Across five I2V generators, TRAIL outperforms WAM by 2.5\% and 4.1\% in bit accuracy under shot-transition and motion prompts, respectively. 
% Qualitative comparisons further show that TRAIL achieves higher bit accuracy in later frames after background-changing shot transitions, with predicted watermark support concentrated on the retained foreground.

% Extensive experiments across five I2V generators show that TRAIL improves watermark recovery over existing baselines, including under frame- and video-level attacks. 
% Qualitative results further demonstrate the robust watermark recovery capability of the proposed from local regions after background-changing shot transitions.
% These gains extend to recovery from local regions after background-changing shot transitions.

% These gains extend to recovery from clips retained after early-frame removal and from local regions after background-changing shot transitions.
\end{abstract}    
\section{Introduction}
\label{sec:intro}

\begin{figure}[t]
  \centering
  \includegraphics[width=\linewidth]{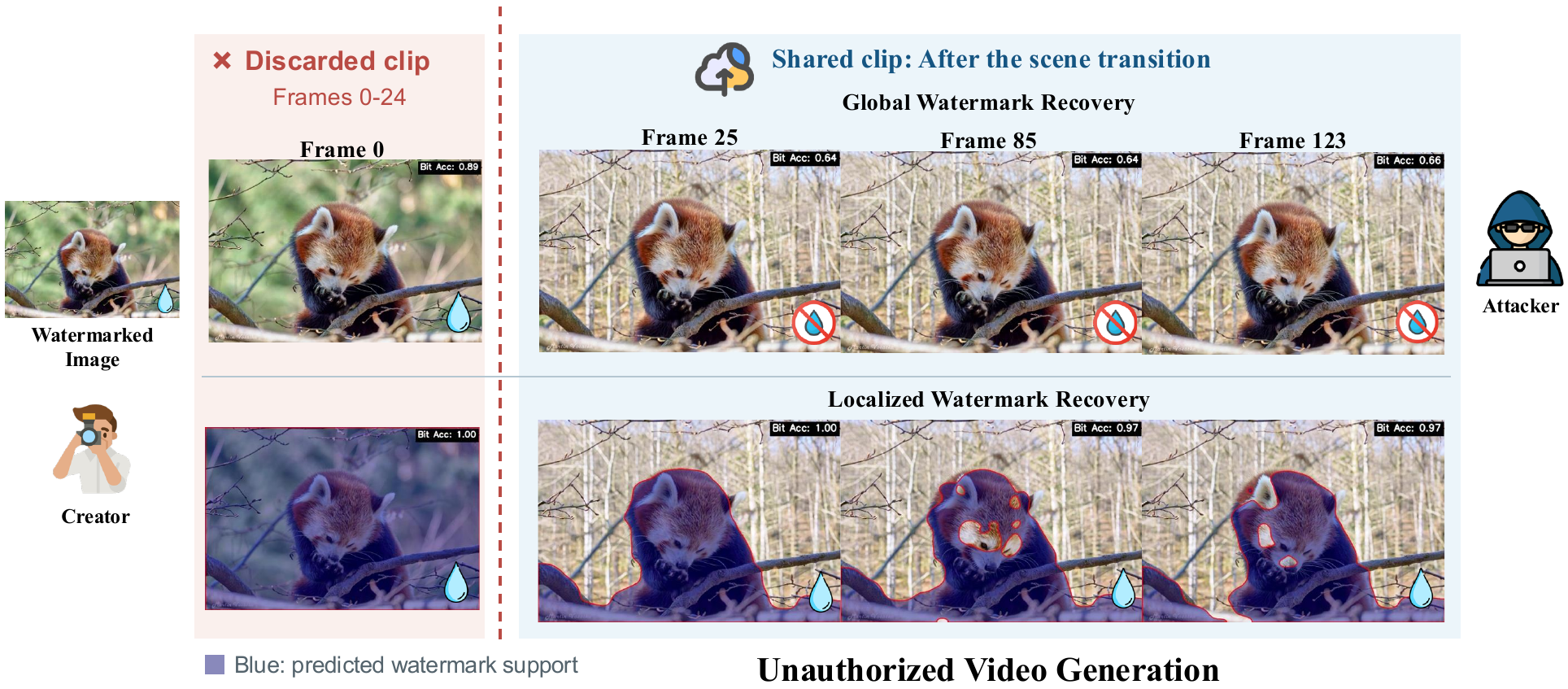}
   \caption{\textbf{Localized watermark recovery from a later clip.}
    An adversary discards early frames of an I2V-generated video and shares only a later clip. Global watermark recovery (WaTeRFlow~\cite{waterflow}) degrades after the background changes, whereas TRAIL maintains high per-frame bit accuracy. Blue overlays indicate the watermark support predicted by the decoder.
    }
    \label{fig:teaser}
   \vspace{-15pt}
\end{figure}

Image watermarking~\cite{wang2002wavelet} plays a fundamental role in copyright protection~\cite{yao2024promptcare}, provenance tracing~\cite{wang2024must}, and content authentication~\cite{rey2002survey}. Recent deep learning-based watermarking methods~\cite{HiDDeN01,stegastamp,DA,TrustMark10,Lu2025VINE,waterflow,zhang2024editguard} have improved robustness to common image distortions, including cropping, compression, and image editing. However, the rapid advancement of image-to-video (I2V) generative models~\cite{StableVideoDiffusion06,yang2025cogvideox,HunyuanVideo07,Wan08,i2vgen,ltx2,minimaxh32026} introduces a new challenge for source provenance tracing.
We consider a protected image used as the conditioning input to an I2V generator. The video may retain recognizable source content while introducing motion, viewpoint changes, and new surroundings. Our goal is to preserve recoverable evidence of source usage. 
Watermark evidence can weaken as the video evolves, allowing an adversary to discard early frames with stronger evidence and share only a later clip~\cite{lot-pass}.
A key limitation of global watermark recovery methods, such as WaTeRFlow~\cite{waterflow}, is that they estimate frame-level message without explicitly localizing watermark-bearing regions. 
This can hinder recovery from I2V outputs, where scene changes may leave usable watermark evidence confined to local regions of individual frames.
As illustrated in~\cref{fig:teaser}, an adversary discards early frames and shares only a later clip after the scene transition. Although the red panda remains recognizable after the background changes, global watermark recovery (e.g., WaTeRFlow~\cite{waterflow}) degrades in the shared clip. TRAIL maintains high per-frame bit accuracy, with predicted watermark support concentrated on the red panda and retained branches.
Localized watermarking methods, including WAM~\cite{WAM09} and MaskWM~\cite{hu2026maskwm}, offer a more targeted recovery strategy by estimating watermark-bearing regions and extracting messages from those regions. 
% This spatial selectivity allows decoding to focus on regions that remain informative when the surrounding scene changes. 
However, these methods are primarily trained for common image distortions, leaving a gap in adapting localized recovery to I2V generation.
In this setting, watermark degradation during I2V generation involves \textbf{temporal effects}, including motion blur, illumination drift, and spatial misalignment; \textbf{multiview variation}, including viewpoint changes and newly visible regions; and \textbf{scene changes}, including background replacement. Without modeling these factors during training, localized watermark recovery remains vulnerable under realistic I2V dynamics.

To address these challenges, we propose \textbf{Temporal Resiliency and Adaptive Instance Localization (TRAIL)}, a localized watermarking framework for I2V provenance tracing. TRAIL introduces a plug-and-play \textbf{I2V-simulated noise layer} for training localized watermark recovery against I2V transformations. Its two-phase strategy combines low-level distortions with instruction-based image editing for camera-view variations and background replacement. An empirical I2V transformation prior guides the sampling of camera-view prompts. This enables I2V-aware watermark training without generating full I2V sequences.

We evaluate TRAIL across five representative I2V generators under motion and shot transition prompts. Experiments assess per-frame recovery, robustness to frame-level attacks and video compression, source-image fidelity, and generated-video quality. TRAIL improves per-frame recovery over existing baselines in both prompt settings. 
% TRAIL improves watermark recovery over existing baselines while maintaining generated-video quality comparable to unwatermarked inputs. 
% After removing early frames, we compare TRAIL's direct decoding against LoT-Pass~\cite{lot-pass} both with and without alignment.

\noindent Our contributions are summarized as follows:
\begin{itemize}

\item We reveal a fundamental mismatch between global watermark recovery and the requirements of I2V provenance tracing, where scene changes can confine usable watermark evidence to local regions.

\item We propose \textbf{TRAIL}, a localized watermarking framework with a plug-and-play \textbf{I2V-simulated noise layer} for robust watermark recovery under I2V generation.

\item We develop a two-phase training strategy combining low-level distortions with instruction-based camera-view editing and background replacement. An empirical I2V transformation prior guides camera-view prompts, while adaptive spatial supervision supports localized recovery without full I2V sampling during watermark training.

\end{itemize}

\section{Related Work}
\label{sec:related_work}

\noindent \textbf{Image and Video Watermarking.}
Digital watermarking has been used for copyright protection, provenance tracing, and content authentication.
Traditional watermarking methods embed signals in spatial~\cite{van1994digital} or frequency domains~\cite{2001wavelet,al2007combined}, while deep watermarking methods~\cite{HiDDeN01,MBRS03,TrustMark10} jointly learn embedding and extraction to balance imperceptibility and robustness. 
HiDDeN~\cite{HiDDeN01} trains a convolutional encoder--decoder with simulated distortions, while MBRS~\cite{MBRS03} mixes real JPEG, simulated JPEG, and noise-free layers during training. Robust-Wide~\cite{RobustWide13} and VINE-R~\cite{Lu2025VINE} improve robustness to instruction-driven image editing, while TrustMark~\cite{TrustMark10} supports arbitrary image resolutions through resolution scaling. Localized watermarking methods, including WAM~\cite{WAM09} and MaskWM~\cite{hu2026maskwm}, enable watermark localization and local extraction from spatial regions. For video watermarking, RivaGAN~\cite{RivaGAN02} combines attention with adversarial training, while VideoSeal~\cite{VideoSeal05} uses temporal watermark propagation and multistage training on images and videos.
% HiDDeN~\cite{HiDDeN01} introduced a convolutional encoder--decoder architecture with differentiable distortions; RivaGAN~\cite{RivaGAN02} uses attention and adversarial training for video watermarking; and MBRS~\cite{MBRS03} improved robustness to JPEG compression through mixed real and differentiable JPEG operations. More recent image watermarking methods address generative and editing-based perturbations. Robust-Wide~\cite{RobustWide13} and VINE-R~\cite{Lu2025VINE} improve robustness against instruction-driven or generative image editing, while TrustMark~\cite{TrustMark10} targets robust extraction under arbitrary resolutions. Localized watermarking methods, including WAM~\cite{WAM09} and MaskWM~\cite{hu2026maskwm}, further enable watermark localization and local extraction from spatial regions. Extending watermarking to videos introduces temporal distortions such as compression, occlusion, noise, and frame dropping. 
% VideoSeal~\cite{VideoSeal05} evaluates video watermarking under such perturbations, while classical methods exploit temporal redundancy or motion cues for robustness.
%
A complementary line of work~\cite{yang2024gaussian,kim2024wouaf,hu2025videoshield,fares2026molm,fares2026spdmark} embeds watermarks within image or video generation. MOLM~\cite{fares2026molm} routes LoRA markers according to binary keys, while SPDMark~\cite{fares2026spdmark} combines selective parameter displacement with frame-specific messages. These approaches require control over the generation process, whereas TRAIL watermarks the source image and requires no access to or modification of the I2V generator.

\noindent \textbf{Watermarking for I2V Generation.}
I2V generation~\cite{StableVideoDiffusion06,yang2025cogvideox,HunyuanVideo07,Wan08,i2vgen,ltx2,minimaxh32026} creates a provenance challenge distinct from embedding watermarks directly into video frames~\cite{RivaGAN02,VideoSeal05}. A watermark embedded in a source image must remain recoverable after generative synthesis introduces motion, viewpoint changes, newly visible regions, and scene changes. LoT-Pass~\cite{lot-pass} and WaTeRFlow~\cite{waterflow} develop training and recovery strategies specifically for I2V. 
LoT-Pass~\cite{lot-pass} simulates temporal evolution through VAE reconstruction and random warping during training, and uses temporal inversion during inference to improve watermark recovery under I2V generation.
WaTeRFlow~\cite{waterflow} combines image and video generation proxies with flow-guided warping and temporal consistency regularization. Both methods use global message decoding without explicitly localizing watermark-bearing regions. TRAIL instead targets localized recovery through a plug-and-play I2V-simulated noise layer. It combines low-level degradations with instruction-based camera-view editing and background replacement, using spatial supervision adapted to the edited content.

% \begin{table}
%   \caption{Results.   Ours is better.}
%   \label{tab:example}
%   \centering
%   \begin{tabular}{@{}lc@{}}
%     \toprule
%     Method & Frobnability \\
%     \midrule
%     Theirs & Frumpy \\
%     Yours & Frobbly \\
%     Ours & Makes one's heart Frob\\
%     \bottomrule
%   \end{tabular}
% \end{table}

\begin{figure*}
  \centering
    \includegraphics[width=\linewidth]{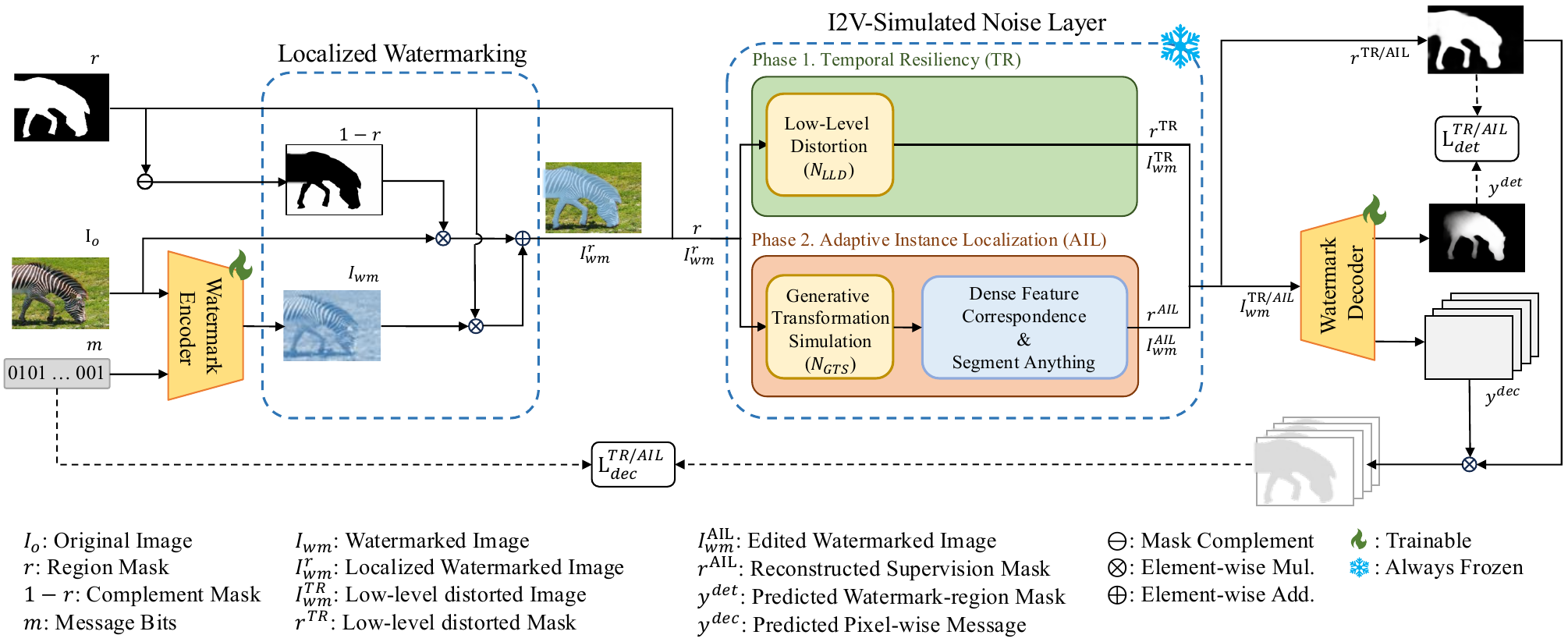}
    \caption{\textbf{Overview of TRAIL.} TRAIL's plug-and-play I2V-simulated noise layer couples transformation simulation with adaptive localization supervision to strengthen per-frame watermark recovery without sampling full I2V sequences during watermark training. Phase~1 models degradation through the Low-Level Distortion (LLD) layer for Temporal Resiliency (TR). Phase~2 uses the Generative Transformation Simulation (GTS) layer to simulate I2V-induced multiview variation and scene changes through instruction-based image editing with Flux Kontext~\cite{labs2025flux1kontextflowmatching}. Image correspondences estimated using RoMa v2~\cite{romav2} guide SAM2~\cite{sam2} in reconstructing supervision masks for the edited instances, supporting Adaptive Instance Localization (AIL).}
    \label{fig:method}
    \vspace{-10pt}
\end{figure*}

\section{Method}
\label{sec:method}
\textbf{Threat Model.}
We consider I2V provenance tracing where the watermark owner controls embedding and extraction but cannot access the I2V generator's internals. An adversary may generate videos from watermarked images, apply frame- or video-level distortions, and discard early frames. We aim to recover the message from the retained video.
% \textbf{Threat Model.}
% We consider an I2V provenance setting in which the watermark owner controls source image embedding and watermark extraction, but has no access to the parameters or internal generation process of the downstream I2V model. An adversary may generate a video from a watermarked image, apply frame- or video-level transformations, and discard early frames. Our goal is to recover the source message from the received video or retained clip.
\noindent \textbf{Overview.}
As discussed in~\cref{sec:intro}, I2V generation challenges watermark recovery through three factors: temporal effects, multiview variation, and scene changes.
To address these challenges, we propose \textbf{Temporal Resiliency and Adaptive Instance Localization (TRAIL)}, a localized watermarking framework for I2V provenance tracing illustrated in~\cref{fig:method}. TRAIL contains two components:
% \noindent \textbf{Overview.}
% As discussed in~\cref{sec:intro}, I2V generation challenges watermark recovery through three interrelated factors: temporal effects, multiview variation, and scene changes.
% To address these challenges, we propose \textbf{Temporal Resiliency and Adaptive Instance Localization (TRAIL)}, a localized watermarking framework for I2V provenance tracing illustrated in~\cref{fig:method}. TRAIL contains two main components:

\begin{itemize}
    \item \textbf{Localized watermarking}, which builds on WAM~\cite{WAM09} for watermark embedding and localized message recovery, and uses region masks during training to retain watermark signals within selected regions.

    \item \textbf{I2V-simulated noise layer}, which exposes the watermark model to I2V-induced transformations during training. Phase~1 approximates low-level signal degradation, while Phase~2 uses instruction-based image editing with source-preserving prompts to simulate camera-view variations and background changes. An empirical I2V transformation prior guides camera-view variations. We reconstruct supervision masks using dense feature matching~\cite{romav2} to train localized recovery on edited images without sampling full I2V sequences during training.
\end{itemize}

\noindent
At inference, the decoder predicts watermark support and aggregates local message estimates from the received frames, without requiring the original source image.

\subsection{Localized Watermarking}
\label{sec:localized}

TRAIL uses WAM~\cite{WAM09} as its localized watermarking backbone. 
We briefly summarize this component to define the notation used in the subsequent I2V-simulated training pipeline. 
Given an input image $I_o$ and an $n$-bit message $m$, the encoder produces a watermarked image
$I_{wm}=Enc_\theta(I_o,m)$. 
The decoder outputs a watermark-region mask $y^{det}$ and pixel-wise message probabilities $y^{dec}$, from which the final message is recovered by aggregating predictions over detected watermarked pixels.
Following WAM, TRAIL applies region masks during training to retain watermark signals within selected regions. Let $r \in \{0,1\}^{h \times w}$ denote a binary region mask.
The resulting localized watermarked image is
\begin{equation}
I_{wm}^{r} = r \odot I_{wm} + (1-r) \odot I_o .
\end{equation}
This image is then passed to the I2V-simulated noise layer described in~\cref{sec:i2v_noise}.

\subsection{I2V-Gap-Calibrated Transformation Prior}
\label{sec:i2v_gap_prior}
To guide Phase~2 camera-view editing, we estimate an empirical transformation prior from probing videos generated by CogVideoX, Hunyuan, and Wan~\cite{yang2025cogvideox,HunyuanVideo07,Wan08}.
We use DINOv2 similarity~\cite{oquab2023dinov2} to select source-traceable keyframes exhibiting visual changes and a vision-language model~\cite{qwen2.5-VL} to label the observed transformations.
From the retained labels, we construct a factorized prior and sample it to generate source-preserving Flux Kontext~\cite{labs2025flux1kontextflowmatching} instructions.
This enables I2V-informed camera-view augmentation without generating full I2V sequences during watermark training.
% Further details are provided in supplementary material.

% To synthesize camera-view variations for Phase~2, we guide instruction-based image editing with a transformation prior estimated from I2V outputs. We generate probing videos with CogVideoX, Hunyuan, and Wan2.1~\cite{yang2025cogvideox,HunyuanVideo07,Wan08} and use DINOv2 similarity~\cite{oquab2023dinov2} to select keyframes that show larger visual changes while preserving recognizable content from the source image. A vision-language model~\cite{qwen2.5-VL} compares each keyframe with its source image and labels the observed camera motion, viewpoint effect, visibility effect, temporal effect, and intensity. We retain pairs whose transformations can be approximated by single-image editing and estimate a factorized prior offline from their labels.
% %
% During Phase~2, we sample transformation attributes from this prior and render them as Flux Kontext~\cite{labs2025flux1kontextflowmatching} instructions that specify the desired edit while asking the editor to preserve source content. This allows us to synthesize camera-view variations without generating full I2V sequences during watermark training. Further details are provided in supplementary material.

%TODO:
\subsection{I2V-simulated Noise Layer}
\label{sec:i2v_noise}

The \textbf{I2V-simulated noise layer} combines low-level distortions with instruction-based image editing to train localized recovery under the three factors in~\cref{sec:intro}. Phase~1 approximates degradation associated with temporal effects, while Phase~2 synthesizes camera-view variations and background changes with adaptive instance localization.

\subsubsection{Phase~1: Temporal Resiliency (TR)}

Phase~1 exposes the watermark model to low-level distortions that approximate motion blur, illumination changes, and spatial misalignment, together with VAE reconstruction artifacts. Given the localized watermarked image $I_{wm}^{r}$ and its mask $r$, the low-level distortion (LLD) layer produces
\begin{equation}
\left(I_{wm}^{TR},r^{TR}\right)
=\mathcal{N}_{LLD}\left(I_{wm}^{r},r\right),
\label{eq:low_level_distortion}
\end{equation}
where $I_{wm}^{TR}$ is the distorted image and $r^{TR}$ is the corresponding mask after any geometric transformation. 
The decoder then predicts the watermark-region mask $y^{det}$ and pixel-wise message probabilities $y^{dec}$, as defined in Sec.~\ref{sec:localized}.

\noindent We optimize the model using both detection and decoding objectives. 
Specifically, the detection loss encourages accurate localization of watermark regions
\begin{equation}
\mathcal{L}^{TR}_{det}
=
\frac{1}{h \times w}
\sum_i
\mathcal{L}_{BCE}
\big(
y^{det}_i,\,
r^{TR}_i
\big) \label{eq:tr_det}
\end{equation}
and the decoding loss is computed over watermarked pixels to recover the embedded message bits
\begin{equation}
\mathcal{L}^{TR}_{dec}
=
\frac{
\sum_i r^{TR}_i
\sum_{k=1}^{n}
\mathcal{L}_{BCE}
\big(
y^{dec}_{i,k},\,
m_k
\big)
}{
n \sum_i r^{TR}_i
}, \label{eq:tr_dec}
\end{equation}
where $y^{det}_i$ denotes the predicted watermark detection score at pixel $i$, $y^{dec}_{i,k}$ denotes the decoded probability of the $k$-th message bit at pixel $i$, $m_k$ is the $k$-th bit of the watermark message, and $\mathcal{L}_{BCE}$ denotes the binary cross-entropy loss. 
The Phase-1 objective is
\begin{equation}
\mathcal{L}^{TR}
=
\lambda_{det}\mathcal{L}^{TR}_{det}
+
\lambda_{dec}\mathcal{L}^{TR}_{dec}.
\end{equation}

\subsubsection{Phase~2: Adaptive Instance Localization (AIL)}
\label{sec:phase2}

\begin{figure}[t]
    \centering
    \includegraphics[width=\linewidth]{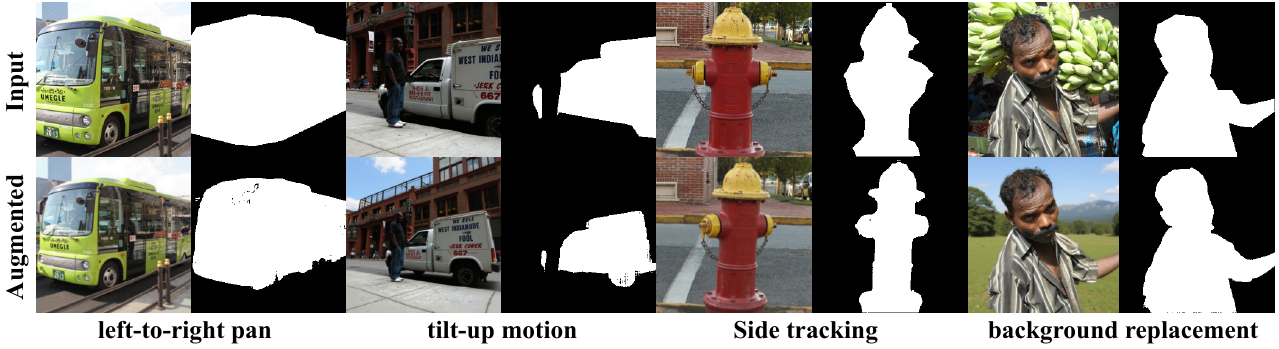}
    \caption{\textbf{Generative transformation simulation
    with adaptive instance localization.}
    The GTS layer uses Flux Kontext~\cite{labs2025flux1kontextflowmatching} for camera-view editing and background replacement. Each example shows the input image and source mask (top) and the edited image and reconstructed supervision mask (bottom). 
    % We derive point prompts from RoMa v2~\cite{romav2} correspondences between the input and edited images and use SAM2~\cite{sam2} to reconstruct the supervision mask.
    }
    \label{fig:flux_example}
    \vspace{-10pt}
\end{figure}

Phase~2 couples generative transformation simulation with
adaptive instance localization to train localized recovery
under viewpoint and background changes.
Specifically, we
introduce a \emph{Generative Transformation Simulation
(GTS) layer} that uses an
instruction-based image editing model~\cite{labs2025flux1kontextflowmatching}
to synthesize edited images through a camera-view branch and a background replacement branch.
We reconstruct supervision masks from image correspondences
to support localized watermark recovery on the edited content. Examples of both editing branches and their reconstructed
supervision masks are shown in~\cref{fig:flux_example}.

\noindent \textbf{Generative Transformation Simulation.}
The \emph{camera-view branch} samples transformation attributes
from the empirical prior in~\cref{sec:i2v_gap_prior} and
translates them into source-preserving instructions for
viewpoint changes and newly visible regions.
The \emph{background replacement branch} uses a separate
instruction that requests a different background while
preserving the foreground instance, its pose and position,
and supporting scene structures.
This branch simulates background changes associated with
scene transitions.

Given the localized watermarked image $I_{wm}^{r}$ and an instruction $\pi$ from either branch, the GTS layer produces
\begin{equation} 
I_{wm}^{AIL} = \mathcal{N}_{GTS} \left( I_{wm}^{r}; \pi \right), 
\label{eq:camera_view_simulation} 
\end{equation}
where $I_{wm}^{AIL}$ denotes the edited watermarked image and $\mathcal{N}_{GTS}$ denotes the editing operator implemented with instruction-based image editing.

% \paragraph{Supervision mask reconstruction.}
\noindent \textbf{Supervision Mask Reconstruction.}
Unlike the parameterized distortions in Phase~1, $\mathcal{N}_{GTS}$ does not provide an explicit mapping from $I_{wm}^{r}$ to $I_{wm}^{AIL}$. 
Consequently, the supervision mask cannot be obtained by directly transforming the region mask.
To reconstruct the supervision mask, we combine dense feature matching~\cite{romav2} with promptable segmentation~\cite{sam2}.
Specifically, we first estimate dense correspondences between the source and edited images as
\begin{equation} 
    \mathcal{K} = \left\{ (p_i,q_i) \right\}_{i=1}^{N} 
    = \Phi_{\mathrm{match}} \left( I_{wm}^{r}, I_{wm}^{AIL} \right), 
    \label{eq:cross_view_matching} 
\end{equation} 
where $p_i$ and $q_i$ are matched coordinates in the source and edited images. 
We instantiate $\Phi_{\mathrm{match}}$ with RoMa v2~\cite{romav2}.

The source mask $r$ is used to convert dense correspondences into compact SAM2 point prompts, rather than passing all matches to the segmenter. 
We first split correspondences according to whether their source-side coordinates $p_i$ fall inside or outside the object mask. 
To avoid ambiguous supervision near object boundaries, we compute foreground and background distance maps and discard candidates whose source points are too close to the mask contour. 
Among the remaining foreground candidates, we select points separately for each connected component using the convex hull of reliable interior matches, so that positive prompts cover the object extent. 
For background candidates, we select a small set of reliable points outside the mask but near the object contour, followed by spatial thinning to remove redundant point prompts. 
The corresponding edited-view coordinates $q_i$ form positive and negative point prompts, denoted by $\mathcal{P}^{+}$ and $\mathcal{P}^{-}$.
These point prompts are passed to SAM2 to reconstruct the supervision mask:
\begin{equation} 
{r}^{AIL} 
= \Phi_{\mathrm{seg}} \left( I_{wm}^{AIL}; \mathcal{P}^{+}, \mathcal{P}^{-} \right), 
\label{eq:cross_view_mask} 
\end{equation} 
where $\Phi_{\mathrm{seg}}$ is instantiated with SAM2~\cite{sam2}, and ${r}^{AIL}$ denotes the reconstructed supervision mask in the edited view.
% If reconstruction fails or yields an empty mask, we revert
% to the localized watermarked source image and its mask,
% $(I_{wm}^{r},r)$.
% Point selection and fallback details are provided in the
% supplementary material.

% \paragraph{Prediction-aware localization.}

\noindent \textbf{Prediction-aware Localization.}
The source annotation and the reconstructed supervision mask
may have different boundary granularity.
In particular, ${r}^{AIL}$ may follow the edited
instance contour more tightly than the polygon-based source
annotation from the COCO dataset.
Consequently, some pixels labeled as background by
${r}^{AIL}$ may retain watermark
evidence propagated from the localized watermarked source
image, making these negative labels potentially unreliable.
Treating all such pixels as equally reliable negatives can
over-penalize plausible watermark predictions.
Among pixels labeled as background, we identify
high-confidence disagreements using
\begin{equation}
    h_i = \mathbb{I}\left[
    \operatorname{sg}\left(y_i^{det}\right)
    > \tau_{\mathrm{conf}}
    \right],
    \label{eq:phase2_conf_indicator}
\end{equation}
where $\operatorname{sg}$ denotes the stop-gradient operator and $\tau_{\mathrm{conf}}$ is a confidence threshold.
The prediction-aware pixel weight is defined as
\begin{equation} 
    \omega_i = {r}^{AIL}_i 
    + \left( 1-{r}^{AIL}_i \right) \lambda_{-} \left[ (1-h_i)+\gamma h_i \right], 
\label{eq:phase2_pixel_weight} 
\end{equation}
where $\lambda_{-}$ controls the contribution of negative pixels and $0<\gamma\leq1$ further downweights negative-labeled pixels with high predicted watermark confidence. 
Thus, positive pixels retain unit weight, ordinary negatives receive weight $\lambda_{-}$, and high-confidence disagreement pixels receive weight $\lambda_{-}\gamma$.

The edited image $I_{wm}^{AIL}$ is fed into the decoder to obtain $y^{det}$ and $y^{dec}$. 
The Phase-2 detection loss follows Eq.~(\ref{eq:tr_det}) but replaces the target mask with ${r}^{AIL}$ and applies the pixel weight $\omega_i$. 
The decoding loss follows Eq.~(\ref{eq:tr_dec}) over the reconstructed object mask. 
The Phase-2 objective is
\begin{equation}
\mathcal{L}^{AIL}
=
\lambda_{det}\mathcal{L}^{AIL}_{det}
+
\lambda_{dec}\mathcal{L}^{AIL}_{dec}.
\end{equation}

\subsection{Training Strategy and Inference}
\label{sec:training}
We initialize TRAIL from pretrained WAM~\cite{WAM09} and jointly fine-tune the encoder and decoder in two phases. 
During Phase~2, the instruction-based image editor and the models used for mask reconstruction remain frozen. When instruction-based image editing is applied, gradients are backpropagated to the encoder through a straight-through estimator~\cite{bengio2013STE}.
During inference, each frame of an I2V-generated video is processed independently by the decoder.
The predicted watermark-region mask $y^{det}$ localizes watermarked pixels, and the message is recovered by aggregating $y^{dec}$ over the detected region as described in Sec.~\ref{sec:localized}.

\begin{table*}[t]
\centering
\caption{\textbf{Watermark robustness under I2V generation.}
``Identity'' denotes decoding directly from the watermarked image.
The shot-transition and motion columns report decoding results for generated frames before any additional processing.
% Shot-transition-prompted and motion-prompted I2V indicate decoding from generated frames without any additional processing.
For LoT-Pass$^{\dagger}$~(w/o TI), we decode each generated frame directly.
Additional evaluations include frame-level attacks applied after I2V generation and video-level compression using H.264, MPEG-4, and VP9.
Attack strengths are specified in the column headers.
The shot-transition-prompted and motion-prompted columns average results over two and three I2V models, respectively.
All video-level compression and frame-level attack columns average results over all five I2V models.
Scores are first averaged over frames within each video, then equally over videos and models.
Bold and underlined values indicate the best and second-best results in each column, respectively.} 
\label{tab:I2V_robustness}
\setlength{\tabcolsep}{3.5pt}
\resizebox{\linewidth}{!}{%
\begin{tabular}{@{}c*{14}{c}@{}}
\toprule
& \multicolumn{14}{c}{\textbf{Bit Acc. (\%) $\uparrow$}} \\
\cmidrule(lr){2-15}
\multirow{4}{*}{\textbf{Method}}
& \multirow{4}{*}{\textbf{Identity}}
& \multicolumn{13}{c}{\textbf{Image-to-Video (I2V)}} \\
\cmidrule(lr){3-15}
& & \multirow{3}{*}{\shortstack{shot-trans.\\prompt}}
& \multirow{3}{*}{\shortstack{motion\\prompt}}
& \multicolumn{3}{c}{Video-level compression}
& \multicolumn{8}{c}{Frame-level attacks} \\
\cmidrule(lr){5-7}\cmidrule(lr){8-15}
& & & & \multicolumn{1}{c}{H.264}
& \multicolumn{1}{c}{MPEG-4}
& \multicolumn{1}{c}{VP9}
& \multicolumn{1}{c}{Resize}
& \multicolumn{1}{c}{Crop}
& \multicolumn{1}{c}{Mask}
& \multicolumn{1}{c}{Contrast}
& \multicolumn{1}{c}{Bright.}
& \multicolumn{1}{c}{Blur}
& \multicolumn{1}{c}{Noise}
& \multicolumn{1}{c}{JPEG} \\
& & & & {CRF=23} & {$q$=5} & {CRF=32}
& {$s$=0.5} & {$a$=0.75} & {$a$=0.15}
& {$\times$1.5} & {$\times$1.5} & {$\sigma$=10}
& {$\sigma$=0.05} & {Q=50} \\
\midrule
\multicolumn{15}{l}{\emph{Global recovery}} \\
\addlinespace[2pt]
Robust-Wide~\cite{RobustWide13}
& \textbf{100.0} & 66.82 & 57.41 & 61.09 & 61.07 & 60.97 & 61.16 & 50.32 & 60.54 & 60.65 & 60.61 & 54.36 & 60.86 & 61.05 \\
VINE-R~\cite{Lu2025VINE}
& 99.92 & 61.11 & 57.83 & 59.11 & 59.16 & 59.10 & 59.13 & 49.97 & 59.11 & 59.06 & 58.93 & 56.43 & 59.06 & 59.13 \\
OmniGuard~\cite{omniguard}
& \underline{99.94} & 70.69 & 72.95 & 71.95 & 71.60 & 71.90 & 72.22 & 64.61 & 69.78 & 69.33 & 69.83 & 60.52 & 70.10 & 71.48 \\
TrustMark~\cite{TrustMark10}
& 99.88 & 66.35 & 68.97 & 67.65 & 66.60 & 67.49 & 67.63 & 69.03 & 63.91 & 64.27 & 65.75 & 53.31 & 66.86 & 66.72 \\
WaTeRFlow~\cite{waterflow}
& 98.16 & 69.71 & 67.83 & 68.54 & 68.42 & 68.62 & 68.57 & 55.00 & 66.08 & 66.39 & 65.66 & \textbf{67.81} & 68.23 & 68.04 \\
LoT-Pass$^{\dagger}$ (w/o TI)~\cite{lot-pass}
& \textbf{100.0} & 69.63 & 68.35 & 68.75 & 67.93 & 68.74 & 68.80 & 52.69 & 67.01 & 66.59 & 66.22 & 60.74 & 65.85 & 67.89 \\
\midrule
\multicolumn{15}{l}{\emph{Localized recovery}} \\
\addlinespace[2pt]
MaskWM-D~\cite{hu2026maskwm}
& \textbf{100.0} & 73.16 & 69.63 & 70.42 & 64.28 & 69.22 & 70.98 & 53.93 & 71.23 & 70.09 & 69.95 & 53.67 & 68.34 & 65.18 \\
MaskWM-ED~\cite{hu2026maskwm}
& \textbf{100.0} & 72.25 & 70.09 & 70.26 & 64.80 & 68.33 & 70.97 & 52.48 & 71.14 & 69.97 & 69.49 & 53.83 & 69.16 & 66.01 \\
WAM~\cite{WAM09}
& 99.81 & 75.88 & 77.10 & 75.16 & 70.07 & 73.57 & 76.46 & \textbf{73.25} & 76.12 & 74.25 & 75.89 & 62.19 & \underline{76.78} & 70.98 \\
\midrule
\rowcolor{gray!10}
TRAIL (P-1)
& \textbf{100.0} & \underline{76.77} & \underline{78.94} & \underline{77.11} & \underline{73.06} & \underline{75.88} & \underline{77.98} & 68.64 & \underline{76.94} & \underline{76.54} & \underline{77.72} & \underline{67.61} & 76.76 & \underline{74.03} \\
\rowcolor{gray!10}
\textbf{TRAIL (P-1 $+$ P-2)}
& \textbf{100.0} & \textbf{78.41} & \textbf{81.24} & \textbf{79.49} & \textbf{75.53} & \textbf{78.61} & \textbf{80.06} & \underline{72.45} & \textbf{78.81} & \textbf{77.89} & \textbf{78.54} & 66.98 & \textbf{78.21} & \textbf{75.63} \\
\bottomrule
\end{tabular}%
}
\end{table*}

\section{Experimental Results}
We evaluate TRAIL on five I2V generators under shot-transition and motion prompts. The primary evaluation measures watermark recovery by directly decoding each generated frame and assesses robustness to frame-level attacks and video compression, source-image fidelity, and video quality. Further analyses examine how temporal alignment and early-frame removal affect recovery.

\subsection{Experimental Settings}
\label{sec:exp_settings}

\noindent\textbf{Implementation details.}
We initialize TRAIL from pretrained WAM~\cite{WAM09} and fine-tune it on MS-COCO~\cite{coco} at $256\times256$ resolution. Phase~2 uses 10{,}000 COCO training images with \textit{Flux Kontext}~\cite{labs2025flux1kontextflowmatching} to simulate camera-view variations and background changes. The Phase~2 model is fine-tuned for three epochs with a base learning rate of $2\times10^{-5}$. 
For the training objectives, we set $\lambda_{det}=1$ and $\lambda_{dec}=6$ in both phases.
For prediction-aware localization in Phase~2, we set $\tau_{\mathrm{conf}}=0.7$, $\lambda_{-}=0.2$, and $\gamma=0.1$. 
We denote the models after Phases~1 and~2 as TRAIL (P-1) and TRAIL (P-1 $+$ P-2), respectively.
% We denote the Phase~1 model as TRAIL (P-1) and the model trained through both phases as TRAIL (P-1 $+$ P-2). 
% Additional training details are provided in the supplementary.

% \noindent\textbf{Implementation details.}
% We initialize TRAIL from a pretrained WAM~\cite{WAM09} checkpoint and fine-tune it on the 118{,}000-image training split of MS-COCO~\cite{coco} at a resolution of $256\times256$.
% We adopt AdamW~\cite{AdamW} as the optimizer, with a batch size of 16 in both phases. 
% Phase~1 runs for 200 epochs, with a linear learning rate warmup from $10^{-6}$ to $10^{-4}$ over the first five epochs, followed by cosine annealing down to $10^{-6}$. For Phase~2, we sample 10{,}000 COCO training images and incorporate \textit{Flux Kontext}~\cite{labs2025flux1kontextflowmatching} to simulate camera-view variations and background changes during training.
% The Phase~2 model is fine-tuned for three epochs with a base learning rate of $2\times10^{-5}$. 
% For the training objectives, we set $\lambda_{det}=1$ and $\lambda_{dec}=6$ in both phases.
% For prediction-aware localization in Phase~2, we set $\tau_{\mathrm{conf}}=0.7$, $\lambda_{-}=0.2$, and $\gamma=0.1$. 
% We denote the Phase~1 model as TRAIL (P-1) and the model trained through both phases as TRAIL (P-1 $+$ P-2).
\noindent\textbf{Baselines.}
We compare TRAIL with nine configurations of eight watermarking baselines listed in~\cref{tab:I2V_robustness}. All baselines use publicly released checkpoints with resolution scaling~\cite{TrustMark10} to support different input resolutions.
In our primary comparison, we decode each generated frame directly.
For all localized recovery methods, we watermark the entire source image and decode from predicted watermark regions.
% Our primary comparison assesses watermark recovery by directly decoding each generated frame. 
% For all localized recovery methods in our evaluation, we embed the watermark across the entire source image and recover the message from the predicted watermark regions in each frame.
We further examine the benefits and limitations of temporal inversion (TI), introduced by LoT-Pass~\cite{lot-pass}, in~\cref{sec:temporal_cropping}. This module aligns later frames to the first frame of the received clip before decoding.

% \noindent\textbf{Baselines.}
% We compare TRAIL with eight watermarking baselines, including Robust-Wide~\cite{RobustWide13}, VINE-R~\cite{Lu2025VINE}, OmniGuard~\cite{omniguard}, TrustMark~\cite{TrustMark10}, WaTeRFlow~\cite{waterflow}, LoT-Pass~\cite{lot-pass}, MaskWM~\cite{hu2026maskwm}, and WAM~\cite{WAM09}.
% We evaluate both MaskWM-D and MaskWM-ED, yielding nine baseline configurations.  
% We evaluate all baselines using publicly released checkpoints and apply resolution scaling~\cite{TrustMark10} to support watermarking at arbitrary image resolutions beyond their native training sizes.
% Our primary comparison assesses watermark recovery by directly decoding each generated frame. We further examine the benefits and limitations of temporal inversion (TI), introduced by LoT-Pass~\cite{lot-pass}, in~\cref{sec:temporal_cropping}. This module aligns subsequent frames to the first frame of the received clip before decoding.

\noindent\textbf{Settings and Datasets.}
We curate a 50-image evaluation dataset from Flickr2K~\cite{Lim_2017_CVPR_Workshops}. 
For MiniMax-H3~\cite{minimaxh32026} and LTX-2.5~\cite{ltx2}, shot transition prompts are designed to encourage background changes while preserving recognizable source content.
For CogVideoX~\cite{yang2025cogvideox}, Hunyuan~\cite{HunyuanVideo07}, and Wan2.1~\cite{Wan08}, motion prompts encourage camera motion and temporal dynamics.
All watermarking methods use the same source images and corresponding prompts for each generator.
Each watermarking configuration produces 50 videos per generator and 250 videos in total. MiniMax-H3 and LTX-2.5 produce 124 and 121 frames per video at 24 fps, respectively, whereas the three generators evaluated under motion prompts produce 49 frames at 8 fps. To assess robustness under challenging conditions in real-world applications, we apply frame-level attacks and H.264, MPEG-4, and VP9 compression to videos from all five generators.
Attack types and strengths are specified in~\cref{tab:I2V_robustness}.

\noindent\textbf{Metrics.}
We measure per-frame bit accuracy, averaged first over frames within each video, then equally over videos and generators. Shot-transition and motion results aggregate two and three generators, respectively, while attack and compression results aggregate all five. We also report Frame Accuracy (FACC) curves, image fidelity (PSNR, SSIM, LPIPS), and five VBench~\cite{vbench} metrics for generated-video quality.

% \noindent\textbf{Metrics.}
% For I2V robustness, we measure \textbf{bit accuracy}, defined as the fraction of embedded bits correctly decoded from each generated frame.
% Scores are first averaged over frames within each video, then equally over videos within each generator and over generators within each evaluation setting.
% Shot transition and motion results average two and three generators, respectively, while attack and compression results average all five.
% We also report \textbf{Frame Accuracy (FACC)} curves, which capture the temporal evolution of watermark recoverability across video frames.
% %
% For watermarked image quality, we measure PSNR, SSIM, and LPIPS between watermarked images and their corresponding unwatermarked originals.
% %
% For generated-video quality, we report five VBench~\cite{vbench} metrics: Subject Consistency (\textbf{SC}), Background Consistency (\textbf{BC}), Imaging Quality (\textbf{IQ}), Temporal Flickering (\textbf{TF}), and Motion Smoothness (\textbf{MS}).
% We follow the VBench evaluation protocols and report scores aggregated across the five generators. 
% Videos generated from the corresponding unwatermarked source images serve as a quality baseline. 
% Per-generator results are provided in the supplementary material. by VBench~\cite{vbench}.

\subsection{Results and Analysis}
\label{sec:exp_results}

\begin{figure*}[tb]
    \centering
    \begin{subfigure}{0.32\linewidth}
        \includegraphics[width=\linewidth]{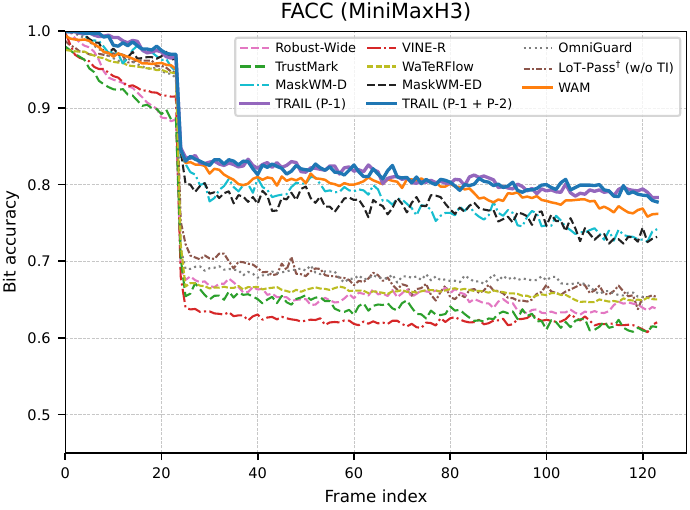}
        \caption{MiniMax-H3}
    \end{subfigure}
    \begin{subfigure}{0.32\linewidth}
        \includegraphics[width=\linewidth]{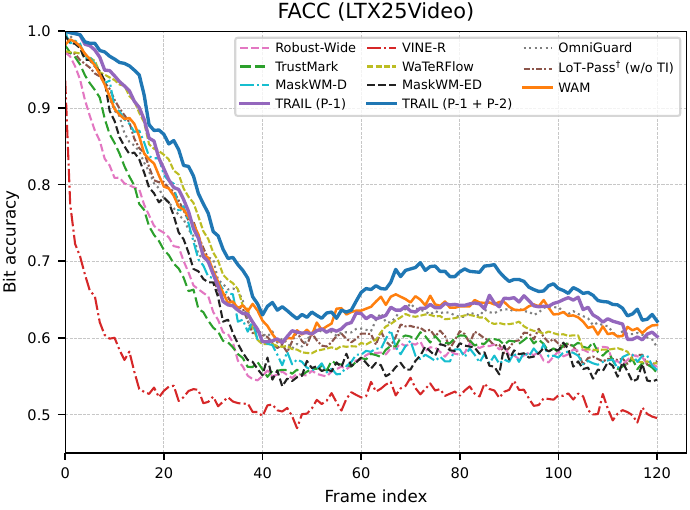}
        \caption{LTX-2.5}
    \end{subfigure}
    \caption{\textbf{FACC} curves of different watermarking methods  under shot-transition prompts. 
    % P-1 and P-2 denote Phase-1 and Phase-2 training, respectively. 
    }
    \label{fig:facc_shot_trans_trend}
\end{figure*}

\noindent\textbf{Direct Decoding of Generated Frames.}
Under shot transition prompts, both generators exhibit a sharp drop in bit accuracy around frames~20--30, corresponding to background-changing shot transitions (\cref{fig:facc_shot_trans_trend}).
These scene changes may leave usable watermark evidence confined to parts of the generated frames.
In subsequent frames, localized recovery methods generally achieve higher bit accuracy than global recovery methods, with the advantage particularly evident on MiniMax-H3 (\cref{fig:facc_shot_trans_trend}(a)).
TRAIL (P-1 $+$ P-2) achieves the highest bit accuracy among the evaluated methods, reaching $78.41\%$ and $81.24\%$ under shot-transition and motion prompts, respectively (\cref{tab:I2V_robustness}). In the shot-transition and motion settings, respectively, TRAIL outperforms WAM by $2.5\%$ and $4.1\%$ and OmniGuard (the strongest global recovery baseline) by $7.72\%$ and $8.29\%$.
% These results outperform WAM by $2.5\%$ and $4.1\%$ and those of OmniGuard, the best among the global recovery baseline, by $7.72\%$ and $8.29\%$, respectively. 

\begin{figure*}[tb]
    \centering
    \begin{subfigure}{0.32\linewidth}
        \includegraphics[width=\linewidth]{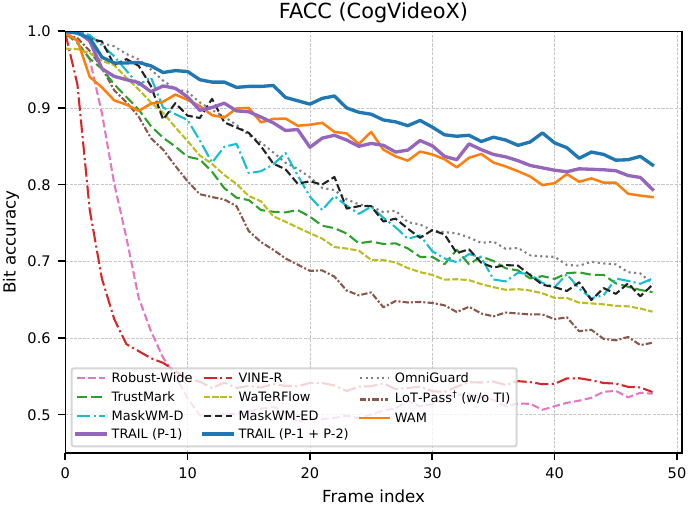}
        \caption{CogVideoX}
    \end{subfigure}
    \begin{subfigure}{0.32\linewidth}
        \includegraphics[width=\linewidth]{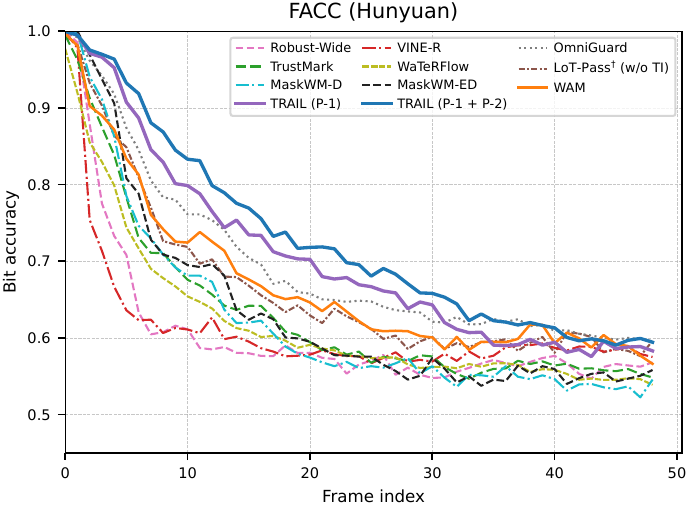}
        \caption{Hunyuan}
    \end{subfigure}
    \begin{subfigure}{0.32\linewidth}
        \includegraphics[width=\linewidth]{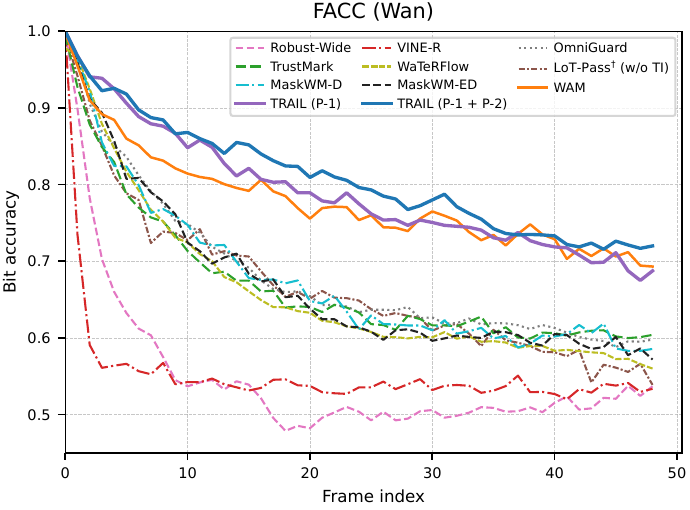}
        \caption{Wan}
    \end{subfigure}
    \caption{\textbf{FACC} curves of different watermarking methods  under motion prompts. 
    % P-1 and P-2 denote Phase-1 and Phase-2 training, respectively. 
    }
    \label{fig:facc_camera_mot_trend}
\end{figure*}

The FACC curves show that TRAIL (P-1 $+$ P-2) generally maintains higher bit accuracy in later frames than other methods (\cref{fig:facc_shot_trans_trend,fig:facc_camera_mot_trend}).
The gains over TRAIL (P-1) are particularly evident in later LTX-2.5 frames under shot transition prompts and extend to all three generators under motion prompts.
These trends are consistent with Phase~2 training using instruction-based camera-view editing and background replacement.
However, recovery remains challenging in later Hunyuan frames, where accuracies decline toward chance level and the gaps between methods narrow.

\noindent\textbf{Robustness to post-generation processing.}
We further assess whether the recovery gains of TRAIL (P-1 $+$ P-2) persist under additional processing of I2V-generated videos.
Specifically, TRAIL (P-1 $+$ P-2) achieves the highest bit accuracy under H.264, MPEG-4, and VP9 compression, reaching $79.49\%$, $75.53\%$, and $78.61\%$, respectively (\cref{tab:I2V_robustness}).
It also achieves the highest accuracy under six of the eight frame-level attacks.
However, severe Gaussian blur remains challenging, with all evaluated methods achieving mean bit accuracies below $70\%$.

\begin{figure*}
  \centering
    \includegraphics[width=\linewidth]{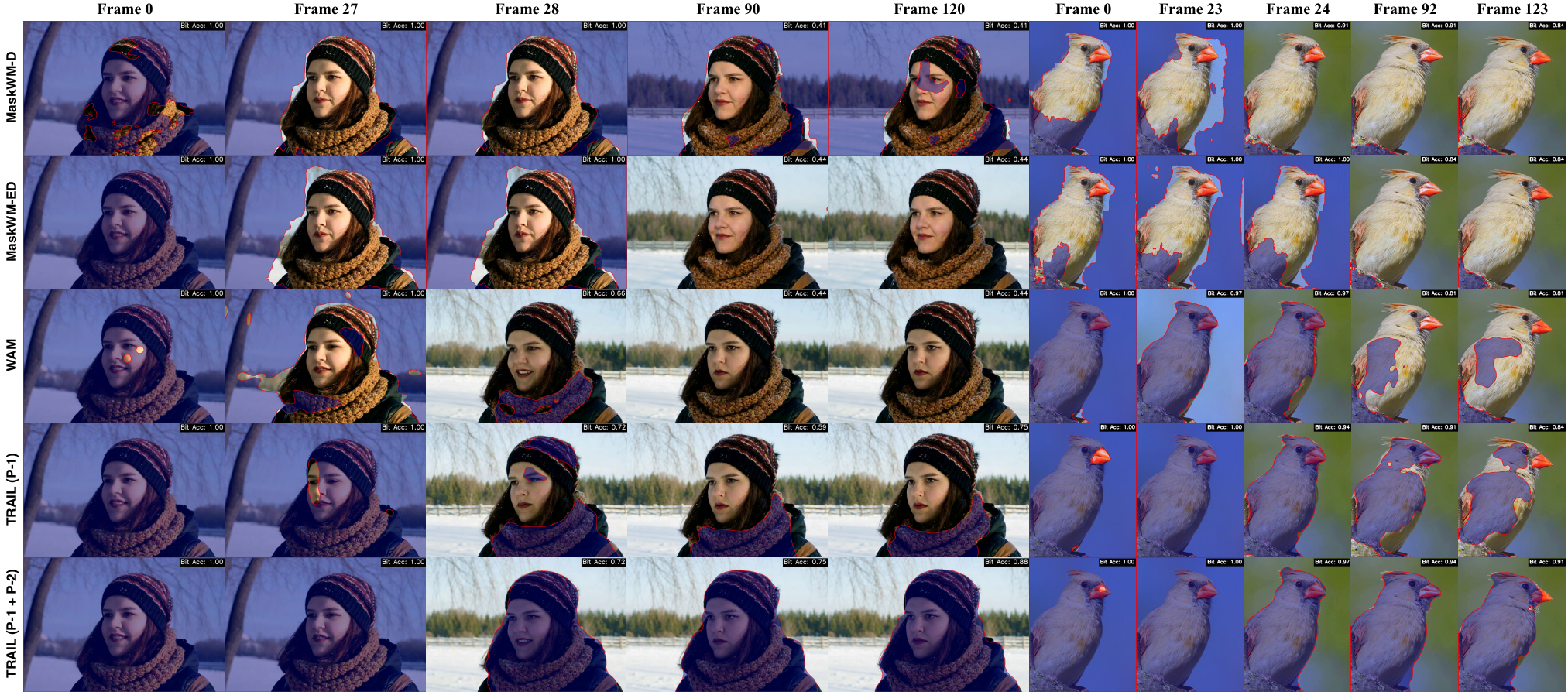}
    \caption{\textbf{Qualitative comparison of localized watermark recovery across I2V-generated frames.} 
    % The left example primarily illustrates accumulated temporal degradation, while the right example highlights substantial viewpoint and pose changes. 
    Red contours indicate the predicted watermark regions, and the corresponding bit accuracy is shown in each frame.}
    \label{fig:vis_results}
    \vspace{-13pt}
\end{figure*}

\noindent\textbf{Localized recovery after background changes.}
\Cref{fig:vis_results} compares predicted watermark support and per-frame bit accuracy among localized recovery methods.
In the LTX-2.5 example (left), MaskWM-D and MaskWM-ED struggle to recover the watermark after background changes.
WAM initially retains some recovery capability, but its predicted support becomes sparse and decoding accuracy deteriorates in later frames.
TRAIL (P-1) sustains higher decoding accuracy further into the sequence.
After Phase~2 training, TRAIL (P-1 $+$ P-2) predicts more extensive support over the retained subject, accompanied by higher bit accuracy.
At frame~120, bit accuracies are $44\%$ for WAM, $75\%$ for TRAIL (P-1), and $88\%$ for TRAIL (P-1 $+$ P-2).

The MiniMax-H3 example (right) shows a background-changing shot transition between frames~23 and~24, while the bird remains recognizable.
After the transition, WAM retains predicted support over parts of the bird.
TRAIL (P-1) maintains foreground predictions as the bird's viewpoint changes in later frames.
Under these viewpoint variations, TRAIL (P-1 $+$ P-2) predicts more extensive support over the retained bird than TRAIL (P-1), accompanied by higher bit accuracy.
At frame~123, the corresponding bit accuracies are $81\%$, $84\%$, and $91\%$, respectively.

These observations are consistent with Phase~2 training, which combines instruction-based camera-view editing and background replacement with supervision masks reconstructed from image correspondences.
The reconstructed masks provide proxy spatial supervision in the edited views.
Joint fine-tuning adapts the encoder and decoder to these simulated transformations, encouraging robust embedding and spatially selective message recovery.
The displayed support represents decoder predictions of surviving watermark evidence.
% The displayed support represents decoder predictions rather than ground-truth locations of surviving watermark evidence.

\noindent\textbf{Image and video quality.}
At the same 32-bit payload, TRAIL (P-1 $+$ P-2) achieves higher bit accuracy than WAM with comparable source-image fidelity (\cref{tab:watermarked_image_quality}).
Its PSNR and SSIM are lower by $0.25$~dB and $0.0006$, respectively, while its LPIPS distance is lower ($0.0180$ vs. $0.0192$).
For generated videos, VBench scores averaged over the five I2V generators are similar across watermarking configurations, with a spread of at most $2.58$ points per metric.
% Across the five generators, all five reported VBench scores for full TRAIL are within $0.21$ points of WAM, including imaging quality ($70.20$ versus $70.19$) and motion smoothness ($98.54$ for both).

% \begin{figure*}
%   \centering
%   \begin{subfigure}{0.68\linewidth}
%     \fbox{\rule{0pt}{2in} \rule{.9\linewidth}{0pt}}
%     \caption{An example of a subfigure.}
%     \label{fig:short-a}
%   \end{subfigure}
%   \hfill
%   \begin{subfigure}{0.28\linewidth}
%     \fbox{\rule{0pt}{2in} \rule{.9\linewidth}{0pt}}
%     \caption{Another example of a subfigure.}
%     \label{fig:short-b}
%   \end{subfigure}
%   \caption{Example of a short caption, which should be centered.}
%   \label{fig:short}
% \end{figure*}

\begin{table}[t]
\centering
\caption{\textbf{Watermarked image and generated video quality.}
We report PSNR, SSIM, and LPIPS for watermarked images and five VBench~\cite{vbench} metrics for generated videos. SC, BC, IQ, TF, and MS denote subject consistency, background consistency, imaging quality, temporal flickering, and motion smoothness, respectively.
% ``Res.'' indicates resolution and ``Cap.'' denotes watermark capacity.
}
\label{tab:watermarked_image_quality}
\footnotesize
\setlength{\tabcolsep}{2pt}
\resizebox{\columnwidth}{!}{%
\begin{tabular}{@{}l*{10}{c}@{}}
\toprule
\multirow{2}{*}{Method}
& \multicolumn{2}{c}{WM. Setting}
& \multicolumn{3}{c}{Image Quality}
& \multicolumn{5}{c}{Video Quality} \\
\cmidrule(lr){2-3}\cmidrule(lr){4-6}\cmidrule(lr){7-11}
& Res. & Cap. & PSNR $\uparrow$ & SSIM $\uparrow$ & LPIPS $\downarrow$
& SC & BC & IQ & TF & MS \\
\midrule
% No Watermark & - &  - & - & - & - & - & - & - & - & - \\
% \midrule
Robust-Wide~\cite{RobustWide13} & 512 &  64 & 40.37 & 0.9964 & 0.0026 & 94.48 & 96.18 & 69.55 & 97.05 & 98.46 \\
VINE-R~\cite{Lu2025VINE}        & 256 & 100 & 34.99 & 0.9919 & 0.0045 & 94.78 & 96.36 & 70.22 & 97.10 & 98.51 \\
OmniGuard~\cite{omniguard}      & 256 & 100 & 38.67 & 0.9890 & 0.0035 & 94.50 & 96.24 & 69.39 & 97.06 & 98.48 \\
TrustMark~\cite{TrustMark10}    & 256 & 100 & 41.37 & 0.9951 & 0.0015 & 94.55 & 96.20 & 69.71 & 97.06 & 98.46 \\
WaTeRFlow~\cite{waterflow}      & 512 & 100 & 40.83 & 0.9962 & 0.0059 & 92.80 & 94.71 & 67.64 & 97.21 & 98.52 \\
LoT-Pass~\cite{lot-pass}        & 256 &  32 & 39.44 & 0.9862 & 0.0115 & 94.41 & 95.92 & 69.90 & 97.13 & 98.56 \\
MaskWM-D~\cite{hu2026maskwm}    & 256 &  32 & 39.20 & 0.9922 & 0.0258 & 92.56 & 94.04 & 68.72 & 97.08 & 98.46 \\
MaskWM-ED~\cite{hu2026maskwm}   & 256 &  32 & 39.27 & 0.9926 & 0.0244 & 92.73 & 94.19 & 68.68 & 97.08 & 98.47 \\
WAM~\cite{WAM09}               & 256 &  32 & 35.46 & 0.9847 & 0.0192 & 94.37 & 95.78 & 70.19 & 97.07 & 98.54 \\
\midrule
\rowcolor{gray!10}
TRAIL (P-1)                    & 256 &  32 & 35.19 & 0.9840 & 0.0178 & 94.63 & 95.91 & 70.16 & 97.10 & 98.55 \\
\rowcolor{gray!10}
\textbf{TRAIL (P-1 $+$ P-2)}    & 256 &  32 & 35.21 & 0.9841 & 0.0180 & 94.58 & 95.88 & 70.20 & 97.09 & 98.54 \\
\bottomrule
\end{tabular}%
}
\vspace{-15pt}
\end{table}

\subsection{Effect of Temporal Inversion}
\label{sec:temporal_cropping}

Our primary evaluation in~\cref{tab:I2V_robustness} measures watermark recovery by directly decoding each generated frame.
LoT-Pass~\cite{lot-pass} introduces temporal inversion (TI) to improve extraction through temporal alignment.
TI uses the first frame of the received video as a reference frame, estimates dense optical flow to each subsequent frame, and resamples each target frame into the reference coordinate system before decoding.
We compare both methods with and without TI on complete videos and after early-frame removal.

% \begin{table}[t]
% \centering
% \caption{\textbf{Direct and aligned watermark recovery.}
% Full denotes complete videos, and Drop removes the first $20\%$ of the generated frames.
% Temporal Inversion (TI) uses the first frame of the received clip as its reference frame.}
% \label{tab:temporal_cropping}
% \footnotesize
% \setlength{\tabcolsep}{3pt}
% \renewcommand{\arraystretch}{1.08}
% \begin{tabular}{@{}lcccc@{}}
% \toprule
% \multirow{2}{*}{Method}
% & \multicolumn{2}{c}{\shortstack{motion\\prompt}}
% & \multicolumn{2}{c}{\shortstack{shot-trans.\\prompts}} \\
% \cmidrule(lr){2-3}\cmidrule(lr){4-5}
% & Full & Drop & Full & Drop \\
% \midrule
% LoT-Pass (w/o TI.)~\cite{lot-pass}
% & 68.35 & 63.99 & 69.63 & 64.04 \\
% LoT-Pass (w/ TI.)~\cite{lot-pass}
% & 85.57 & 71.51 & 75.83 & 66.72 \\
% \midrule
% TRAIL (P-1 $+$ P-2) (w/o TI.)
% & 81.24 & 78.21 & 78.41 & 74.03 \\
% TRAIL (P-1 $+$ P-2) (w/ TI.)
% & 90.34 & 80.42
% & 84.46 & 75.66 \\
% \bottomrule
% \end{tabular}
% \vspace{-5pt}
% \end{table}
\begin{table}[t]
\centering
\caption{\textbf{Effect of temporal inversion (TI) on mean bit accuracy (\%).}
% Mean per-frame bit accuracy (\%), averaged over frames within each video, then equally over videos and generators.
% Shot transition and motion results aggregate two and three generators, respectively, with 50 videos per generator.
Full denotes complete videos, and Drop removes the first $20\%$ of frames using floor rounding.
TI uses the first frame of the received clip as its reference, including after early-frame removal.
% The highest mean accuracy in each column is shown in bold.
}
\label{tab:temporal_cropping}
\footnotesize
\setlength{\tabcolsep}{3pt}
\renewcommand{\arraystretch}{1.08}
\begin{tabular}{@{}lcccc@{}}
\toprule
\multirow{2}{*}{Method}
& \multicolumn{2}{c}{\shortstack{Shot-trans.\\prompts}}
& \multicolumn{2}{c}{\shortstack{Motion\\prompts}} \\
\cmidrule(lr){2-3}\cmidrule(lr){4-5}
& Full & Drop & Full & Drop \\
\midrule
LoT-Pass (w/o TI)~\cite{lot-pass}
& 69.63 & 64.04 & 68.35 & 63.99 \\
LoT-Pass (w/ TI)~\cite{lot-pass}
& 75.83 & 66.72 & 85.57 & 71.51 \\
\midrule
TRAIL (P-1 $+$ P-2) (w/o TI)
& 78.41 & 74.03 & 81.24 & 78.21 \\
TRAIL (P-1 $+$ P-2) (w/ TI)
& \textbf{84.46} & \textbf{75.66}
& \textbf{90.34} & \textbf{80.42} \\
\bottomrule
\end{tabular}
\vspace{-10pt}
\end{table}

\noindent\textbf{Complete videos.}
On complete videos, TI improves LoT-Pass by $6.20\%$ and $17.22\%$ under shot transition and motion prompts, respectively (\cref{tab:temporal_cropping}).
TRAIL also benefits from TI, with additional gains of $6.05\%$ and $9.10\%$, respectively.
In the shot-transition setting, direct TRAIL decoding already achieves higher mean bit accuracy than LoT-Pass with TI ($78.41\%$ vs.\ $75.83\%$), while LoT-Pass with TI performs better under motion prompts.
These comparisons suggest that temporal alignment may not fully address the challenges posed by scene changes, highlighting the importance of robust direct decoding in later frames.

\begin{figure}[t]
    \centering
    \includegraphics[width=\linewidth]{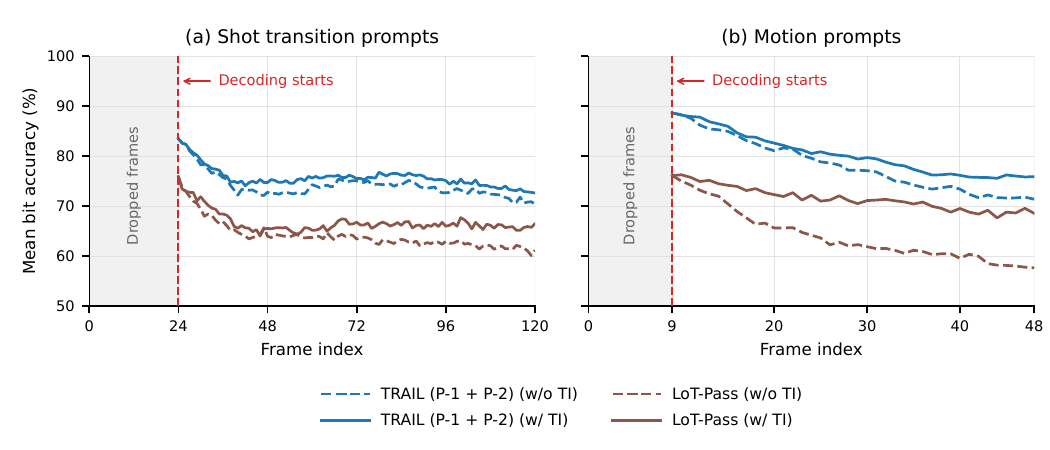}
    \caption{\textbf{Per-frame watermark recovery after early-frame removal.}
    FACC curves after discarding the first $20\%$ of each video, averaged equally over the two generators under shot transition prompts (left) and the three generators under motion prompts (right), with 50 videos per generator.
    % Gray regions indicate discarded frames, and red dashed lines mark the first retained frame used as the TI reference.
    % The x-axis preserves original frame indices.
    % The shot transition panel uses the common 97 retained frames, corresponding to indices 24--120.
    % Dashed and solid curves denote direct decoding and decoding with TI, respectively.
    }
    \label{fig:drop_frame_facc}
    \vspace{-15pt}
\end{figure}

\noindent\textbf{Recovery after early-frame removal.}
We next consider an adversary who discards early frames and shares only a later clip.
We remove the first $20\%$ of the frames and reinitialize TI using the first retained frame.
Direct TRAIL decoding achieves $74.03\%$ and $78.21\%$ bit accuracy under shot transition and motion prompts, respectively.
These scores exceed those of LoT-Pass with TI by $7.31\%$ and $6.70\%$ (\cref{tab:temporal_cropping}).
The FACC curves show higher mean bit accuracy for direct TRAIL decoding than for LoT-Pass with TI throughout both plotted ranges (\cref{fig:drop_frame_facc}).
These results support our motivation to strengthen direct localized recovery from later frames when early frames are unavailable.

\section{Conclusion}

We introduced \textbf{TRAIL}, a localized watermarking framework for I2V provenance tracing. Its plug-and-play \textbf{I2V-simulated noise layer} combines low-level distortions with instruction-based camera-view editing and background replacement in two training phases. An empirical I2V transformation prior guides camera-view editing, while masks reconstructed from image correspondences provide adaptive spatial supervision. This enables I2V-aware watermark training without sampling full I2V sequences. Experiments across five I2V generators demonstrate improved per-frame recovery under motion and shot transition prompts, together with robustness to frame-level attacks and video compression. These gains come with source-image fidelity comparable to WAM. Qualitative examples further demonstrate recovery from local regions associated with recognizable source content after background changes.

\newpage
{
    \small
    \bibliographystyle{ieeenat_fullname}
    \bibliography{main}
}


\end{document}